\documentclass[sigconf]{acmart}
\usepackage{graphicx}
\DeclareRobustCommand{\iconcheck}{%
  \raisebox{-0.15em}{\includegraphics[height=0.95em]{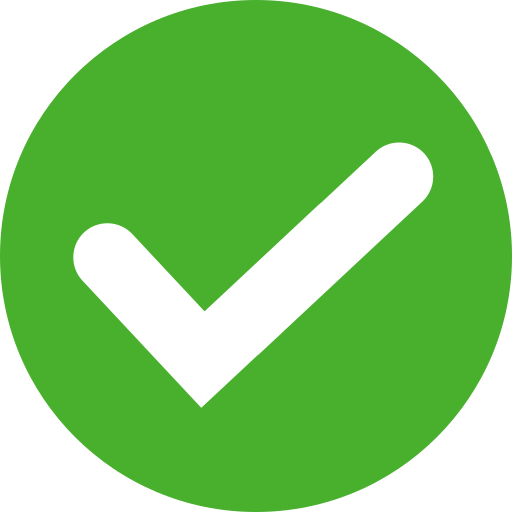}}%
}
\DeclareRobustCommand{\iconpartial}{%
  \raisebox{-0.15em}{\includegraphics[height=0.95em]{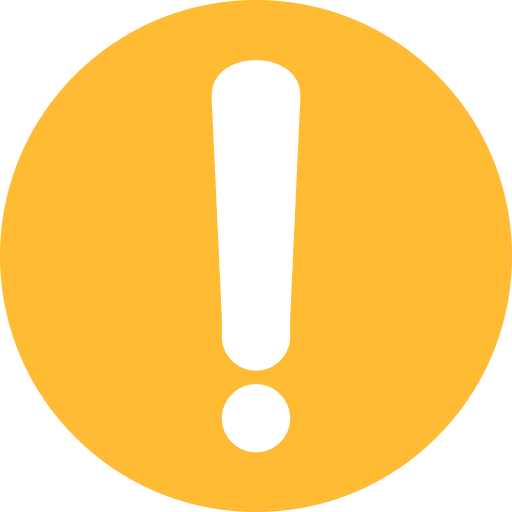}}%
}
\DeclareRobustCommand{\iconabsent}{%
  \raisebox{-0.15em}{\includegraphics[height=0.95em]{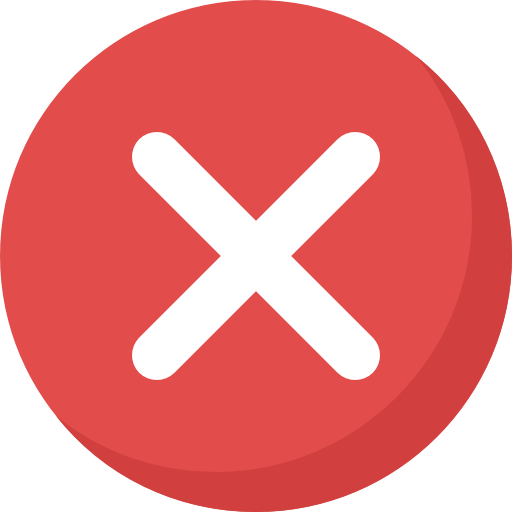}}%
}
\usepackage[table]{xcolor}
\usepackage{booktabs}
\usepackage{multirow}
\usepackage{graphicx}
\usepackage[table]{xcolor}   %
\usepackage{booktabs}         %
\usepackage{balance}
\definecolor{tabBlue}{HTML}{DCEEEF}
\definecolor{tabYellow}{HTML}{F8EDC9}
\definecolor{tabPink}{HTML}{F6D9D5}
\definecolor{tabOurs}{HTML}{EAF4F4}
\AtBeginDocument{%
  }

\acmConference[MM '26]{Proceedings of the 34th ACM International Conference on Multimedia}{November 10--14, 2026}{Rio de Janeiro, Brazil}
\acmBooktitle{Proceedings of the 34th ACM International Conference on Multimedia (MM '26), November 10--14, 2026, Rio de Janeiro, Brazil}

\copyrightyear{2026}
\acmYear{2026}
\setcopyright{cc}
\setcctype{by}
\acmConference[MM '26]{Proceedings of the 34th ACM International Conference on Multimedia}{November 10--14, 2026}{Rio de Janeiro, Brazil}
\acmBooktitle{Proceedings of the 34th ACM International Conference on Multimedia (MM '26), November 10--14, 2026, Rio de Janeiro, Brazil}
\acmDOI{10.1145/3767308.3836103}
\acmISBN{979-8-4007-2213-4/2026/11}

\begin{document}

\title{Fetch, Frame, and Focus: Retrieval-Augmented Panoramic-Spotlight Memory for Scalable Vector Graphics Generation}

\author{Qingman Wu}
\orcid{0009-0008-2862-0881}
\email{wuqm25@mail2.sysu.edu.cn}
\affiliation{%
  \institution{Sun Yat-Sen University}
  \department{School of Intelligent Systems Engineering}
  \city{Shenzhen}
  \state{Guangdong}
  \country{China}}

\author{Hanhui Li}
\correspondingauthor
\orcid{0000-0002-9838-6532}
\email{lihh77@mail.sysu.edu.cn}
\affiliation{%
  \institution{Sun Yat-Sen University}
  \department{School of Intelligent Systems Engineering}
  \city{Shenzhen}
  \state{Guangdong}
  \country{China}}

\author{Xujie Zhang}
\orcid{0000-0002-1954-9357}
\email{zhangxj59@mail2.sysu.edu.cn}
\affiliation{%
  \institution{Sun Yat-Sen University}
  \department{School of Intelligent Systems Engineering}
  \city{Shenzhen}
  \state{Guangdong}
  \country{China}}

\author{Kun Xiang}
\orcid{0009-0006-5277-515X}
\email{xiangk123@gmail.com}
\affiliation{%
  \institution{Sun Yat-Sen University}
  \department{School of Intelligent Systems Engineering}
  \city{Shenzhen}
  \state{Guangdong}
  \country{China}}

\author{Terry Jingchen Zhang}
\orcid{0009-0009-1271-4696}
\email{tjczox@outlook.com}
\affiliation{%
  \institution{Vector Institute}
  \city{Toronto}
  \state{Ontario}
  \country{Canada}}

\author{Xiaodan Liang}

\orcid{0000-0003-3213-3062}
\email{xdliang328@gmail.com}
\affiliation{%
  \institution{Sun Yat-Sen University}
  \department{School of Intelligent Systems Engineering}
  \city{Shenzhen}
  \state{Guangdong}
  \country{China}}
\renewcommand{\shortauthors}{Qingman Wu et al.}

\begin{abstract}
Current autoregressive generation of scalable vector graphics (SVG) often struggles to maintain structural coherence and geometric fidelity, leading to part omission, layout drift, and repetitive strokes. This limitation arises from their purely text-conditioned decoders that decode SVGs directly from prompts without visual references. To address this, we present \emph{Fetch, Frame, and Focus} (\textbf{F$^{3}$SVG}), a retrieval-augmented framework for decoder-side visual guidance injection in text-to-SVG generation. Specifically, given a prompt, \textbf{Fetch} retrieves relevant reference SVGs via CLIP-based text similarity search, decomposes each reference into ordered path groups, and extracts \emph{scene tokens} and \emph{detail tokens}. \textbf{Frame} compresses the scene tokens into a \emph{Panoramic Memory} that provides persistent compositional guidance, while \textbf{Focus} encodes the detail tokens into \emph{Spotlight Memory} slots that preserve group-specific structure and are accessed through a lightweight token-conditioned router. Both memories are injected only into the late layers of a frozen autoregressive decoder, preserving single-pass decoding and the backbone architecture.
Furthermore, we conduct systematic ablations to identify principles for incorporating these memory modules into cutting-edge models like OmniSVG. Extensive experiments on MMSVGBench show that F$^{3}$SVG consistently improves upon OmniSVG across quality metrics while adding only 257M trainable parameters (3.3\% of a frozen 7.6B backbone), and remains competitive with proprietary closed-source models like GPT-5.4. These results suggest that retrieval-guided memory injection is an effective, lightweight, and architecture-preserving route to stronger autoregressive SVG generation.
\end{abstract}


\begin{teaserfigure}
  \includegraphics[width=\textwidth]{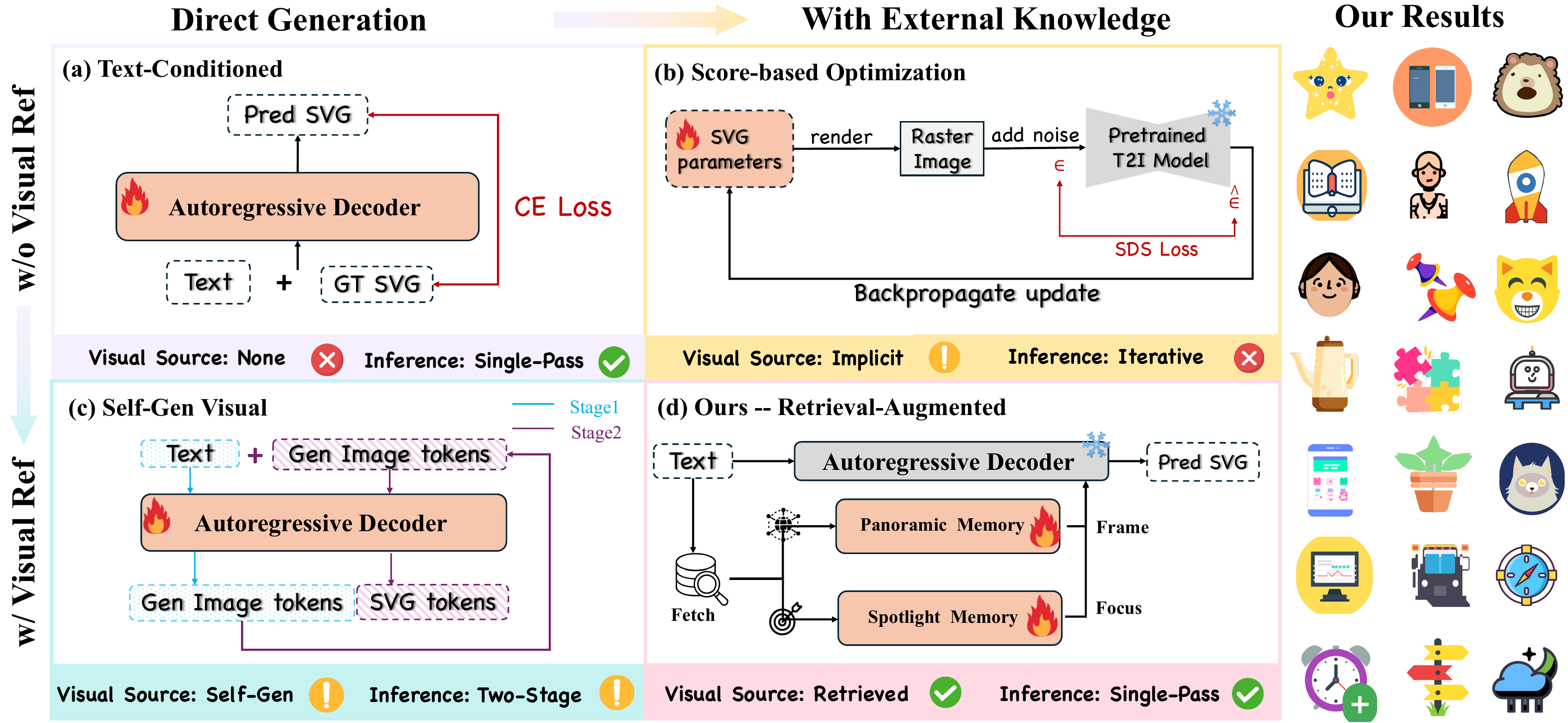}
\caption{Text-to-SVG generation paradigms (left) and SVGs generated by F$^{3}$SVG (right). Left: (a) Text-conditioned methods decode directly from text without visual reference. (b) Score-based optimization methods exploit external text-to-image priors only through iterative render-and-optimize loops. (c) Self-generated visual methods first synthesize image tokens internally as visual guidance and then decode SVGs in a second stage. (d) F$^{3}$SVG occupies the lower-right quadrant by retrieving external visual references, decomposing them into panoramic and spotlight memories, and injecting them into a frozen autoregressive decoder while preserving single-pass inference. \mbox{Icon legend: \iconcheck~present, \iconpartial~partial, \iconabsent~absent.}}
  \Description{A teaser figure for F3SVG. The left side shows a four-quadrant taxonomy of text-to-SVG generation methods: text-conditioned autoregressive decoding without visual reference, score-based optimization with implicit external priors, self-generated visual conditioning with two-stage inference, and the proposed retrieval-grounded method with explicit retrieved visual references and single-pass decoding. The right side shows a gallery of representative SVG outputs generated by the proposed method, including diverse icons and illustrations.}
  \label{fig:teaser}
\end{teaserfigure}

\maketitle

\section{Introduction}

Scalable Vector Graphics (SVGs) provide a compact, semantically editable, and resolution-independent representation for visual content, and are widely used in graphic design, web development, UI prototyping, and digital illustration. Earlier learned vector-graphics representations explored stroke-level recurrent, variational, and hierarchical formulations~\cite{SketchRNN, SVG-VAE, DeepSVG, Im2Vec}. Since SVGs encode a scene as a sequence of drawing commands, such as paths, curves, fills, and layering operations, they are naturally suitable for large language models (LLMs): recent progress in text-to-SVG mainly follows the autoregressive route that serializes SVGs into token sequences and generates them token by token~\cite{Iconshop, StarVector, LLM4SVG, SVGen, OmniSVG, InternSVG}. This formulation is elegant and scalable, but it becomes brittle once target SVGs consist of many parts and deep compositional hierarchies, or require long-range spatial coordination.

We observe three recurring failure modes in current text-to-SVG models. First, \emph{part omission}: semantically necessary components such as limbs, accessories, or background elements are simply dropped. Second, \emph{layout drift}: spatial relationships degrade over decoding horizons, producing misplaced or disproportionate compositions. Third, \emph{repetitive strokes}: the decoder falls into local loops and emits redundant drawing commands. We trace these failures to a common cause that current autoregressive decoders generate without explicit visual reference during decoding. SVG generation sits at an unusual interface between language and vision. Its syntax is sequential and text-like, making it amenable to language modeling, yet the object being generated is fundamentally visual, requiring the model to maintain composition, geometry, and part structure over a long sequence. Text prompts specify \emph{what} to draw, but provide limited context for \emph{how} to compose the SVG program. Therefore, effective text-to-SVG generation requires retrieved visual references during decoding, rather than text conditioning alone.

As shown in Figure~\ref{fig:teaser}, prior text-to-SVG methods occupy three nearby settings and partially address the above failures: autoregressive text-conditioned models without explicit visual reference~\cite{Iconshop, StarVector, LLM4SVG, SVGen, InternSVG, OmniSVG}; optimization-based methods that exploit external priors only through rasterization objectives or iterative refinement~\cite{DiffVG, VectorFusion, SVGDreamer, Chat2SVG}; and methods that generate internal visual guidance before SVG decoding~\cite{DuetSVG}. What remains missing is a single-pass autoregressive design with explicit, structured external visual reference during decoding.

To fill in the above paradigm gap, we introduce \emph{Fetch, Frame, and Focus} (\textbf{F$^{3}$SVG}), a retrieval-augmented framework for decoder-side visual guidance in text-to-SVG generation. Given a text prompt, the \textbf{Fetch} stage retrieves a small set of reference SVGs through CLIP-based text similarity search, decomposes each reference into ordered path groups by partitioning paths along drawing order, and converts both the full references and their groups into two sets of visual tokens: \emph{scene tokens} that encode scene-level compositional context and \emph{detail tokens} that preserve group-level structural context. The \textbf{Frame} stage compresses the scene tokens into a compact \emph{Panoramic Memory} that captures overall layout, part inventory, and composition. The \textbf{Focus} stage encodes group-level detail tokens into dynamic \emph{Spotlight Memory} slots that retain fine-grained group-level structure. During decoding, a lightweight router selects the most relevant spotlight slot for each generation step, while both memory streams are injected into late decoder layers, combining a persistent compositional scaffold with selectively accessed detail context.

Beyond introducing a stronger model, we seek to investigate how retrieved visual reference should be integrated into autoregressive SVG decoding. Through a series of systematic experiments, we distill three design principles: visual references should remain structurally decomposed rather than flattened; group-level context should be selectively accessed rather than uniformly broadcast; and visual guidance is most effective when injected into late decoder layers rather than spread uniformly across depth. Guided by these principles, our framework strengthens a base autoregressive model while preserving its single-pass decoding and the underlying backbone architecture, and remains competitive with frontier general-purpose models on text-to-SVG generation.

Our contributions can be summarized as follows:

\begin{itemize}
  \item We identify the lack of visual reference as a key limitation of autoregressive text-to-SVG generation, and present F$^{3}$SVG to leverage explicit visual reference in a lightweight manner.

  \item We introduce an adaptive dual-path memory injection paradigm that consists of panoramic memory for modeling overall SVG structures and spotlight memory for capturing group-level details.

  \item We derive three generalizable design principles for reference-guided SVG generation: preserve structural decomposition, access group-level context selectively, and integrate visual guidance in late decoder layers.
\end{itemize}

\section{Related Work}

\subsection{SVG Models}
Research on SVG generation spans several paradigms. Early work \cite{SketchRNN, DeepSVG, SVG-VAE, Im2Vec} modeled vector graphics as sequences of strokes, paths, or latent hierarchies. A second line focuses on differentiable rasterization and optimization-based vector synthesis, including DiffVG~\cite{DiffVG}, LIVE~\cite{LIVE}, CLIPDraw~\cite{CLIPDraw}, CLIPasso~\cite{CLIPasso}, VectorFusion~\cite{VectorFusion}, SVGDreamer~\cite{SVGDreamer}, and Chat2SVG~\cite{Chat2SVG}. More recent text-conditioned approaches move toward direct SVG program generation with autoregressive transformers or LLMs, including IconShop~\cite{Iconshop}, StarVector~\cite{StarVector}, LLM4SVG~\cite{LLM4SVG}, SVGen~\cite{SVGen}, Reason-SVG~\cite{Reason-SVG}, SVGThinker~\cite{SVGThinker}, InternSVG~\cite{InternSVG}, IntroSVG~\cite{IntroSVG}, and OmniSVG~\cite{OmniSVG}. Recent multimodal SVG efforts such as UniSVG~\cite{UniSVG}, InternSVG~\cite{InternSVG}, OmniSVG~\cite{OmniSVG}, and DuetSVG~\cite{DuetSVG} broaden the scope of SVG generation and understanding, but in the text-to-SVG setting, they still do not provide explicit external visual references during decoding. In contrast, our method grounds a frozen autoregressive decoder with explicit, externally retrieved, and structurally organized visual references while preserving single-pass decoding.

\subsection{General Foundation Models}
Foundation models have shifted generation from task-specific architectures toward general-purpose interfaces built on frozen pretrained backbones. Modern LLMs support long-context modeling, instruction following, and structured program synthesis, making them suitable for sequential generation tasks~\cite{Llama32,StarCoder2}. Multimodal models such as Flamingo, BLIP-2, and Qwen2.5-VL further demonstrate that frozen language backbones can be effectively adapted through lightweight visual interfaces~\cite{Flamingo,BLIP-2,Qwen2.5-VL}. Meanwhile, object-centric and slot-based representations preserve visual information as decomposed, addressable units~\cite{SlotAttention}. Following these principles, we augment a frozen multimodal autoregressive backbone with compact visual memories that provide persistent global context and selectively accessed local context.

\section{Method}
\subsection{Overview}
\label{sec:overview}

Given a text prompt $t$, our goal is to autoregressively generate an SVG token sequence $\mathbf{s} = (s_1, s_2, \ldots, s_L)$ that faithfully realizes the described visual content. We build upon OmniSVG~\cite{OmniSVG}, a pretrained autoregressive SVG model based on Qwen2.5-VL-7B~\cite{Qwen2.5-VL} with 28 transformer layers. We fix the backbone and only optimize the introduced memory modules.

\begin{figure*}[t]
  \centering
  \includegraphics[width=\textwidth]{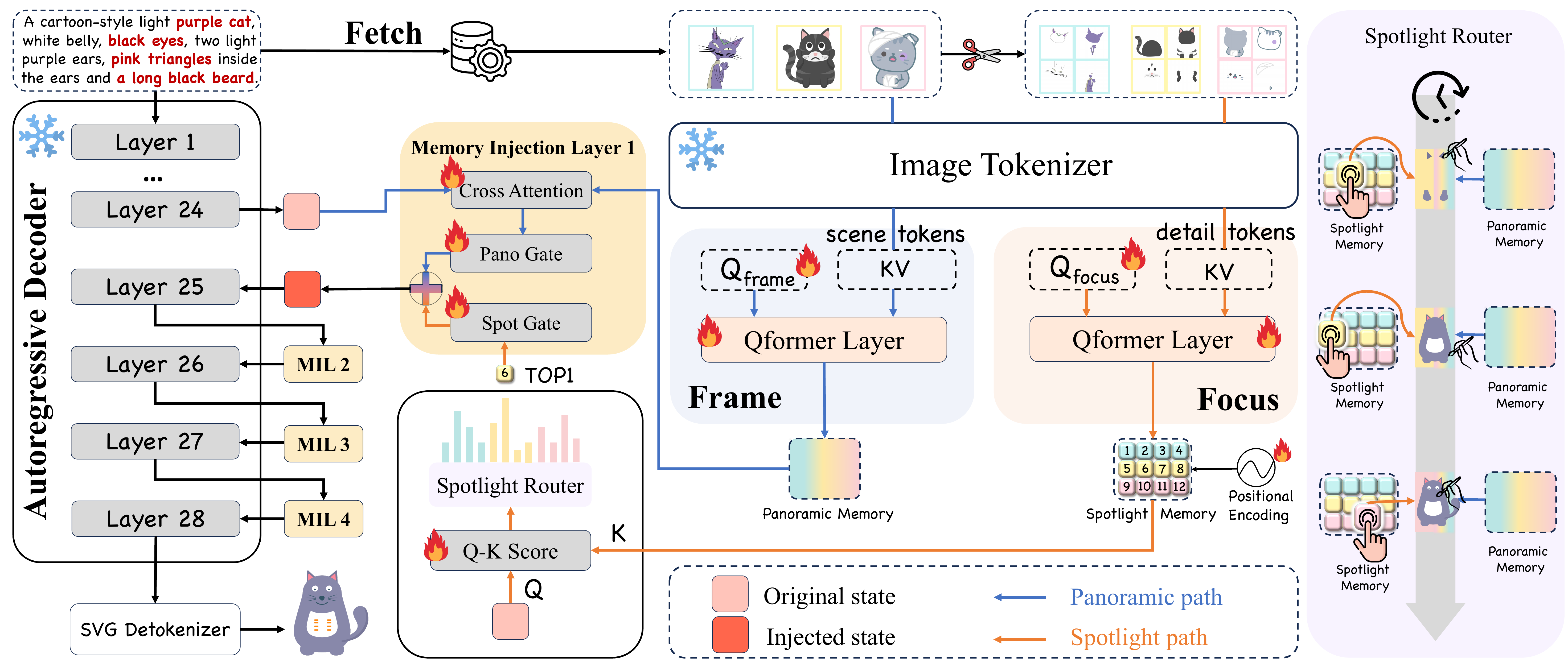}
 \caption{Overview of \textbf{F$^3$SVG} (Fetch, Frame, and Focus). Given a text prompt, \textbf{Fetch} retrieves reference SVGs and decomposes each into ordered path groups. A frozen image tokenizer converts the full references and their group renderings into \emph{scene tokens} and \emph{detail tokens}. \textbf{Frame} compresses the scene tokens into a \emph{Panoramic Memory}, while \textbf{Focus} encodes each group into a spatially tagged \emph{Spotlight Memory} slot. The center inset shows the shared architecture of a memory injection layer, and MIL 1--4 on the left denote the four \emph{Memory Injection Layers} inserted after decoder layers 25--28; these layers share the same structure but use different parameters. During decoding, the panoramic pathway is injected persistently as global compositional context, whereas the spotlight pathway is selected token-by-token by the \emph{Spotlight Router}. The right panel illustrates three successive decoding steps for a cat example: when generating the pink inner ear, the tail, and the whiskers, panoramic memory remains continuously available, while the routed spotlight slot changes with the current local drawing decision. Blue denotes the panoramic-memory pathway; orange denotes the spotlight-memory pathway.}
  \Description{Architecture diagram of the F3SVG framework showing the three-stage pipeline.}
  \label{fig:framework}
\end{figure*}

Figure~\ref{fig:framework} illustrates the overall pipeline of F$^3$SVG. Given a text prompt, the \textbf{Fetch} stage (Sec.~\ref{sec:fetch}) retrieves the top-$K$ reference SVGs via CLIP-based text similarity search and decomposes each into $G$ ordered groups by partitioning paths along drawing order, producing two sets of visual tokens: \emph{scene tokens} from full reference images and \emph{detail tokens} from individual group sub-images. The \textbf{Frame} stage (Sec.~\ref{sec:frame}) compresses the scene tokens into a $P$-slot \emph{Panoramic Memory}, $\mathbf{M}_{\mathrm{pan}} \in \mathbb{R}^{P \times d}$, where $d$ is the feature dimension of the backbone. The \textbf{Focus} stage (Sec.~\ref{sec:focus}) independently encodes each of the $K{\times}G$ groups, producing a bank of spatially tagged \emph{Spotlight Memory} slots, $\mathbf{M}_{\mathrm{spot}} \in \mathbb{R}^{S \times d}$, from which a dot-product router dynamically selects the most relevant entry conditioned on the hidden states. Both the two memories are injected into the last four layers of the backbone through dual-path memory injection modules with adaptive scalar gating (Sec.~\ref{sec:injection}). The panoramic memory acts as a persistent compositional scaffold broadcast to all decoding tokens, while the spotlight memory provides on-demand access to fine-grained structural detail. The entire framework introduces approximately 257M trainable parameters, which is about 3.3\% of the frozen 7.6B backbone.

\subsection{Fetch: Retrieving Visual Reference}
\label{sec:fetch}
The role of the fetch stage is not merely to retrieve similar SVGs, but to preserve contextual information that is beneficial for generation. Particularly, we focus on context on two levels, scene context at the reference level and local context at the group level. The fetch stage proceeds as follows:

\noindent\textbf{Offline reference retrieval.}
We encode all SVG descriptions in a reference corpus with a frozen CLIP-ViT-L/14 text encoder. We normalize the resulting embeddings and construct a retrieval corpus on them with FAISS~\cite{FAISS}. During training, retrieval is amortized offline rather than repeated inside every optimization step to reduce computational cost. Concretely, we cache the top-$K$ reference IDs for each training sample once (excluding self-matches), and both the retrieval results and their corresponding features required by later stages. The same retrieval corpus is used during inference with prompts as queries.

\noindent\textbf{Ordered group decomposition.}
An SVG is an ordered sequence of \texttt{<path>} elements. We assign each path a complexity score that combines a type-weighted count of its drawing commands with the spatial extent of its bounding box. Each reference is partitioned into $G$ ordered path groups using a complexity-balanced heuristic; full details are provided in the supplementary material.

For each group $g_i$, we record a spatial tag
\begin{equation}
\mathbf{m}_i = [c_x,\, c_y,\, w,\, h,\, z_{\mathrm{start}},\, z_{\mathrm{end}}],
\label{eq:spatial_tag}
\end{equation}
where $(c_x, c_y, w, h)$ denotes the normalized center and size of the bounding box of the group, and $z_{\mathrm{start}}, z_{\mathrm{end}} \in [0,1]$ encode the start and end positions in the SVG drawing order, with $z{=}0$ corresponding to the first path and $z{=}1$ to the last.

\noindent\textbf{Dual visual reference construction.}
From the retrieved references, we derive two token sequences using the frozen visual encoder of Qwen2.5-VL~\cite{Qwen2.5-VL}. The scene tokens are obtained by encoding the full reference images, while the detail tokens are obtained on images rendered by each group separately:
\begin{equation}
\mathbf{X}_{\mathrm{scene}} \in \mathbb{R}^{K \times T \times d}, \qquad \mathbf{X}_{\mathrm{detail}} \in \mathbb{R}^{N_s \times T \times d},
\label{eq:scene_tokens}
\end{equation}
where $N_s = K \times G$ and $T$ denote the length of tokens for each reference. The scene tokens capture holistic compositional context, whereas the detail tokens preserve group-level structural context tied to the ordered groups.

\subsection{Frame: Panoramic Memory}
\label{sec:frame}

Each retrieved reference provides a complete but reference-specific view of how the described content might be structured as an SVG. Part inventory, spatial layout, and expected complexity tend to recur across the retrieved set; however, reference-specific details such as exact stroke geometry naturally diverge. Therefore, we design the frame stage to distill the shared scene-level patterns into a compact panoramic memory, leaving group-level details to be handled selectively by the subsequent focus stage.

We flatten the scene tokens from all $K$ references into $\mathbf{X}_{\mathrm{flat}} \in \mathbb{R}^{KT \times d}$. These tokens are then projected to a $d_q$-dimensional space and jointly encoded by a 6-layer Q-Former~\cite{BLIP-2} with $P$ learnable queries:
\begin{equation}
\mathbf{M}_{\mathrm{pan}} =
\mathrm{Proj}_{\mathrm{out}}
\Bigl(
\mathrm{QFormer}\bigl(
\mathbf{Q}_{\mathrm{pan}},\,
\mathrm{Proj}_{\mathrm{in}}(\mathbf{X}_{\mathrm{flat}})
\bigr)
\Bigr),
\label{eq:panoramic}
\end{equation}
where the output is projected back to the original $d$-dimensional space. The design of joint encoding across references allows the queries to attend to all scene tokens simultaneously, reinforcing shared compositional cues while averaging out reference-specific variation. Furthermore, squeezing the scene tokens into the panoramic memory acts as an information bottleneck, as $P\ll KT$. This allows holistic information, like layout and spatial part arrangement, to be retained while suppressing fine-grained stroke geometry. The resulting panoramic memory is broadcast to every decoding position as persistent scene-level context.

\subsection{Focus: Spotlight Memory}
\label{sec:focus}

\noindent\textbf{Group-wise spotlight encoding.}
The panoramic memory stabilizes composition, but its compression might discard the fine-grained geometry needed for token-level drawing decisions. Therefore, we introduce the focus stage to retain the retrieved group decomposition and leverage it to construct a group-level spotlight memory.

Each of the $N_s$ retrieved groups is encoded independently by a shared-weight Q-Former with the same configuration as in Eq. (\ref{eq:panoramic}). To encourage the model to preserve the most relevant context, the spotlight memory uses a single learnable query per group, yielding exactly one slot for each retrieved group. This one-slot-per-group design is deliberate: the retrieved groups are heterogeneous, often occupying different positions in the SVG drawing order and carrying distinct local geometric signatures. Mixing them too early would blur part boundaries and collapse heterogeneous local context into another scene-level summary. Preserving one slot for one ordered retrieved group instead maintains a one-to-one correspondence between the group-level context and an addressable memory slot. For group $i$, we compute
\begin{equation}
\hat{\mathbf{v}}_i =
\mathrm{Proj}_{\mathrm{out}}
\Bigl(
\mathrm{QFormer}_{\mathrm{shared}}
\bigl(
\mathbf{q}_{\mathrm{spot}},\,
\mathrm{Proj}_{\mathrm{in}}(\mathbf{X}_{\mathrm{detail}}^{(i)})
\bigr)
\Bigr),
\label{eq:spotlight_raw}
\end{equation}
where $\mathbf{q}_{\mathrm{spot}}$ denotes the shared spotlight query. To preserve slot identity after shared encoding, each slot is further augmented with spatial identity. A learned group-ID embedding $\mathbf{e}_{\mathrm{id}}^{(i)}$ identifies group $i$ in the $S$-slot bank, and a two-layer MLP maps the spatial tag $\mathbf{m}_i$ in Eq.~(\ref{eq:spatial_tag}) to the decoder dimension. The final spotlight slot is
\begin{equation}
\mathbf{M}_{\mathrm{spot}}^{(i)}
=
\mathrm{LN}
\bigl(
\hat{\mathbf{v}}_i
+ \mathbf{e}_{\mathrm{id}}^{(i)}
+ \mathrm{MLP}_{\mathrm{tag}}(\mathbf{m}_i)
\bigr).
\label{eq:spotlight_slot}
\end{equation}
Stacking the resulting slots yields the spotlight memory bank $\mathbf{M}_{\mathrm{spot}}$.

\noindent\textbf{Spotlight Router.}
Even after the local context has been organized into slots, the decoder should not consume all slots at every step. At a given decoding position, most retrieved groups are irrelevant to the current drawing decision, and averaging over all slots is prone to re-mixing the to-be-preserved context. We therefore introduce a sparse router over the spotlight memory bank.

Let $\mathbf{h} \in \mathbb{R}^{L \times d}$ denote the decoder hidden states at an injection layer. The router first projects the hidden states and the spotlight memory into a shared routing space:
\begin{equation}
\mathbf{q} = W_q\,\mathrm{LN}(\mathbf{h}),
\qquad
\mathbf{k} = W_k\,\mathbf{M}_{\mathrm{spot}},
\label{eq:router_proj}
\end{equation}
where $W_q, W_k \in \mathbb{R}^{d \times d_r}$ are learned projections and $d_r$ is the routing dimension. The routing scores are defined as
\begin{equation}
\mathrm{score}_{\ell j}
=
\frac{\mathbf{q}_\ell \cdot \mathbf{k}_j}{\sqrt{d_r}},
\qquad
\mathbf{p}^{\mathrm{full}}_\ell
=
\mathrm{softmax}(\mathrm{score}_{\ell :}),
\label{eq:router_score}
\end{equation}
where $\mathbf{p}^{\mathrm{full}}_\ell$ is the full routing distribution over all $N_s$ spotlight slots. We compute an entropy-based confidence as
\begin{equation}
\mathrm{conf}_\ell
=
1 - \frac{H(\mathbf{p}^{\mathrm{full}}_\ell)}{\log N_s},
\label{eq:router_conf}
\end{equation}
which reflects how decisively the current decoder state prefers a small set of slots. The routed local context is then produced by sparse top-$k$ routing. Let $\mathcal{J}_\ell$ denote the indices of the top-$k$ scores in $\mathrm{score}_{\ell :}$. We define
\begin{equation}
\tilde{p}_{\ell j}
=
\begin{cases}
\dfrac{\exp(\mathrm{score}_{\ell j})}
{\sum_{m \in \mathcal{J}_\ell} \exp(\mathrm{score}_{\ell m})},
& j \in \mathcal{J}_\ell, \\[8pt]
0, & \text{otherwise},
\end{cases}
\label{eq:router_sparse_prob}
\end{equation}
and aggregate the spotlight memory as
\begin{equation}
\Delta_{\mathrm{spot},\ell}
=
\sum_{j=1}^{N_s} \tilde{p}_{\ell j}\,\mathbf{M}_{\mathrm{spot}}^{(j)}.
\label{eq:router_top1}
\end{equation}
The spotlight slots are used directly as values, without an additional value projection.

In this paper, we set $k{=}1$ to use the routing as hard top-1 selection:
\begin{equation}
i^\star_\ell = \arg\max_j \mathrm{score}_{\ell j},
\qquad
\Delta_{\mathrm{spot},\ell} = \mathbf{M}_{\mathrm{spot}}^{(i^\star_\ell)}.
\label{eq:router_hard_top1}
\end{equation}
Thus, each decoding position consults exactly one spotlight slot, while the injection strength is modulated by the confidence from the full routing distribution. The focus stage is therefore sparse and token-conditioned, providing complementary group-level context to the scene-level guidance selected in the frame stage.

\begin{table*}[t]
\centering
\caption{Quantitative comparison on MMSVGBench. ``Venue/Source'' reports the publication venue when available, or the source type for models released via technical reports or official announcements. ``Scale'' reports released model/backbone size when a clear single backbone is available; for MoE models, we report total/active parameters. ``Proprietary model'' denotes proprietary models, and ``--'' indicates that scale is not directly comparable. SR denotes SVG validity rate. Best values in each metric column are shown in bold. $\uparrow$: higher is better; $\downarrow$: lower is better.}
\label{tab:main_results}
\scriptsize
\setlength{\tabcolsep}{2.5pt}
\renewcommand{\arraystretch}{1.08}
\begin{tabular*}{0.98\textwidth}{@{\extracolsep{\fill}}l c c ccccc @{\hskip 5pt} ccccc@{}}
\toprule
 &  &  & \multicolumn{5}{c}{\textbf{MMSVG-Icon}} & \multicolumn{5}{c}{\textbf{MMSVG-Illustration}} \\
\cmidrule(lr){4-8} \cmidrule(lr){9-13}
Method
  & Venue/Source
  & Scale
  & SR\,(\%) & FID\,$\downarrow$ & CLIP-T\,$\uparrow$ & Aes.\,$\uparrow$ & HPS\,$\uparrow$
  & SR\,(\%) & FID\,$\downarrow$ & CLIP-T\,$\uparrow$ & Aes.\,$\uparrow$ & HPS\,$\uparrow$ \\
\midrule

\rowcolor{gray!8} \multicolumn{13}{c}{\textbf{\textit{General-Purpose VLMs / LLMs}}} \\[1pt]
\quad Qwen2.5-VL~\cite{Qwen2.5-VL}
  & Tech. Rep.'25
  & 7B
  & 99.3 & 162.8 & 0.2346 & 4.08 & 0.2233
  & 94.0 & 169.3 & 0.1920 & 4.08 & 0.2039 \\
\quad Qwen2.5-VL~\cite{Qwen2.5-VL}
  & Tech. Rep.'25
  & 72B
  & 100 & 157.9 & 0.2770 & 4.46 & 0.2389
  & 94.7 & 158.7 & 0.2308 & 4.13 & 0.2183 \\
\quad DeepSeek-3.2~\cite{DeepSeekV32}
  & Official Rel.'25
  & 671B/37B
  & 100 & 163.1 & 0.2744 & 4.44 & 0.2448
  & 100 & 169.5 & 0.2572 & 4.76 & 0.2442 \\
\quad GLM-5~\cite{GLM5}
  & Tech. Rep.'26
  & 744B/40B
  & 100 & 101.9 & 0.2904 & 4.72 & 0.2569
  & 100 & 172.0 & \textbf{0.2887} & 4.94 & 0.2328 \\
\quad Kimi-K2.5~\cite{KimiK25}
  & Tech. Rep.'26
  & 1T/32B
  & 100 & 154.7 & 0.2834 & 4.62 & 0.2633
  & 100 & 174.3 & 0.2842 & 4.80 & 0.2384 \\
\quad MiMo-v2-Flash~\cite{MiMoV2Flash}
  & Official Rel.'25
  & 309B/15B
  & 100 & 156.8 & 0.2790 & 4.66 & 0.2525
  & 100 & 169.8 & 0.2507 & 4.70 & 0.2376 \\
\quad GPT-5.4~\cite{GPT54}
  & Official Rel.'26
  & Proprietary model
  & 100 & 100.2 & 0.2955 & 4.79 & \textbf{0.2717}
  & 100 & 166.8 & 0.2868 & \textbf{4.99} & \textbf{0.2639} \\

\addlinespace[4pt]
\rowcolor{gray!8} \multicolumn{13}{c}{\textbf{\textit{Optimization-Based Methods}}} \\[1pt]
\quad VectorFusion~\cite{VectorFusion}
  & CVPR'23
  & --
  & 91.3 & 211.2 & 0.2914 & 4.52 & 0.2346
  & 100 & 220.5 & 0.2591 & 4.84 & 0.2633 \\
\quad SVGDreamer~\cite{SVGDreamer}
  & CVPR'24
  & --
  & 100 & 227.1 & \textbf{0.3005} & 4.89 & 0.2587
  & 100 & 236.7 & 0.2722 & 4.95 & 0.2379 \\
\quad Chat2SVG~\cite{Chat2SVG}
  & CVPR'25
  & --
  & 98.7 & 171.5 & 0.2773 & 4.43 & 0.2392
  & 96.7 & 189.9 & 0.2335 & 4.27 & 0.2386 \\

\addlinespace[4pt]
\rowcolor{gray!8} \multicolumn{13}{c}{\textbf{\textit{Autoregressive Text-to-SVG Models}}} \\[1pt]
\quad IconShop~\cite{Iconshop}
  & TOG/SIGA'23
  & 1.3B
  & 100 & 169.2 & 0.2622 & 4.24 & 0.2328
  & 100 & 167.8 & 0.2338 & 4.10 & 0.2085 \\
\quad SGP-RL~\cite{SGP-RL}
  & NeurIPS Wkshp.'25
  & 7B
  & 99.3 & 111.3 & 0.2839 & 4.66 & 0.2429
  & 99.3 & 125.3 & 0.2564 & 4.76 & 0.2405 \\
\quad UniSVG~\cite{UniSVG}
  & ACM MM'25
  & 7B
  & 76.7 & 159.7 & 0.2163 & 3.57 & 0.1875
  & 54.0 & 273.8 & 0.1128 & 2.47 & 0.1191 \\
\quad InternSVG~\cite{InternSVG}
  & ICLR'26
  & 8B
  & 100 & 95.3 & 0.2807 & 4.80 & 0.2410
  & 95.3 & 155.5 & 0.2473 & 4.61 & 0.2251 \\
\quad IntroSVG~\cite{IntroSVG}
  & CVPR'26
  & 7B
  & 100 & 95.3 & 0.2651 & 4.65 & 0.2416
  & 100 & 92.4 & 0.2433 & 4.64 & 0.2283 \\
\quad SVGen (Llama 3.2)~\cite{SVGen,Llama32}
  & ACM MM'25
  & 3B
  & 100 & 161.2 & 0.2336 & 4.15 & 0.2256
  & 100 & 181.3 & 0.1900 & 4.14 & 0.2149 \\
\quad SVGen (Qwen2.5)~\cite{SVGen}
  & ACM MM'25
  & 3B
  & 99.3 & 157.8 & 0.2369 & 4.19 & 0.2265
  & 96.7 & 181.1 & 0.2266 & 4.26 & 0.2158 \\
\quad SVGen (Qwen2.5-Coder)~\cite{SVGen}
  & ACM MM'25
  & 7B
  & 100 & 100.9 & 0.2646 & 4.36 & 0.2339
  & 98.0 & 148.8 & 0.2341 & 4.50 & 0.2224 \\
\quad SVGen (StarCoder2)~\cite{SVGen,StarCoder2}
  & ACM MM'25
  & 3B
  & 100 & 155.9 & 0.2405 & 4.25 & 0.2393
  & 100 & 91.7 & 0.2150 & 4.44 & 0.2149 \\
\quad OmniSVG~\cite{OmniSVG}
  & NeurIPS'25
  & 7.6B
  & 98.7 & 146.5 & 0.2667 & 4.56 & 0.2672
  & 100 & 153.9 & 0.2432 & 4.56 & 0.2231 \\
\midrule
\textbf{F$^3$SVG (Ours)}
  & Ours
  & \textbf{7.6B+257M}
  & 99.3 & \textbf{90.9} & 0.2862 & \textbf{4.97} & 0.2711
  & 100 & \textbf{90.0} & 0.2626 & 4.91 & 0.2447 \\
\bottomrule
\end{tabular*}
\end{table*}

\subsection{Dual-Path Memory Injection}
\label{sec:injection}

Having constructed a scene-level panoramic memory and a group-level spotlight memory, the remaining question is how these memories should intervene in a frozen autoregressive decoder without collapsing their distinct roles. We address this with a dual-path memory injection paradigm. Panoramic memory is injected as persistent scene-level guidance, whereas spotlight memory is injected through a sparse, token-conditioned pathway. Both are introduced only in the last four decoder layers, where the retrieved references can most directly shape concrete spatial and geometric decisions during SVG generation.

With $\tilde{\mathbf{h}}=\mathrm{LN}(\mathbf{h})$ denoting the hidden features after layer normalization, the panoramic path provides persistent scene-level guidance through a multi-head cross-attention (MHA):
\begin{equation}
\Delta_{\mathrm{pan}}
=
\mathrm{MHA}
\bigl(
\tilde{\mathbf{h}},
\mathbf{M}_{\mathrm{pan}},
\mathbf{M}_{\mathrm{pan}}
\bigr).
\label{eq:pan_inject}
\end{equation}
The spotlight path provides group-level guidance through the router:
\begin{equation}
\Delta_{\mathrm{spot}},\ \mathrm{conf}
=
\mathrm{Router}
\bigl(
\tilde{\mathbf{h}},
\mathbf{M}_{\mathrm{spot}}
\bigr).
\label{eq:spot_inject}
\end{equation}
The two paths are fused residually through learnable scalar gates:
\begin{equation}
\mathbf{h}'
=
\mathbf{h}
+ \tanh(\alpha_{\mathrm{pan}})\,\Delta_{\mathrm{pan}}
+ \tanh(\alpha_{\mathrm{spot}})\,\mathrm{conf}\,\Delta_{\mathrm{spot}},
\label{eq:gated_fusion}
\end{equation}
where $\alpha_{\mathrm{pan}}$ and $\alpha_{\mathrm{spot}}$ are independent per-layer scalars initialized to $0.05$. This small initialization keeps the augmented decoder close to the pretrained backbone at the start of training. Overall, panoramic memory provides persistent global context, while spotlight memory contributes selective local context.

\section{Experiments}

\begin{figure*}[t]
  \centering
  \includegraphics[width=\textwidth]{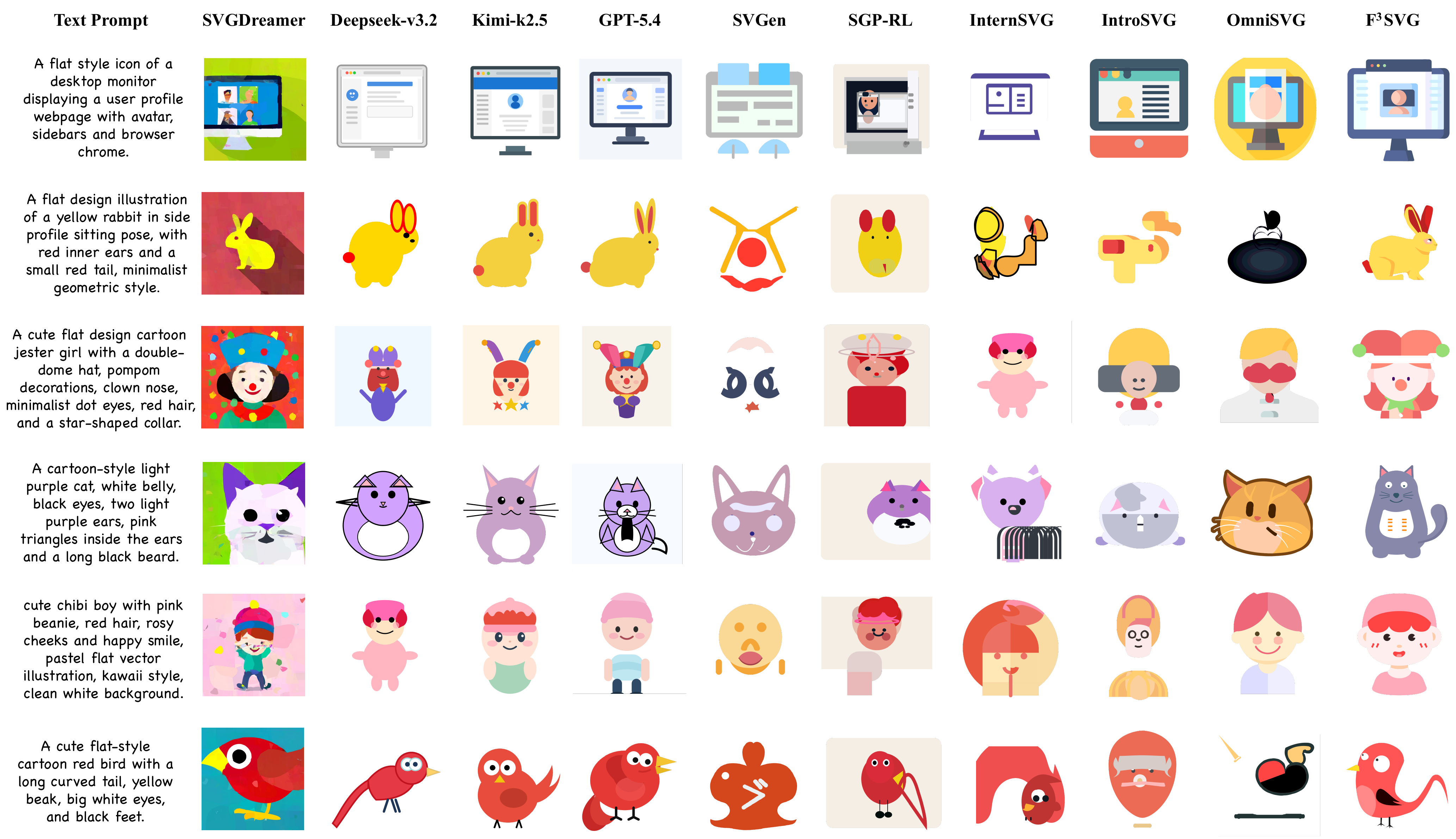}
  \caption{Qualitative comparison across optimization-based methods, specialized SVG generation models, frontier general-purpose models, and F$^3$SVG. F$^3$SVG produces more complete and coherent SVGs.}
  \label{fig:qualitative}
\end{figure*}

\subsection{Experimental Setup}
\label{sec:setup}

\noindent\textbf{Datasets.} We train our model on 250K SVGs sampled from MMSVG-Illustration~\cite{OmniSVG}. We evaluate on the text-to-SVG task of MMSVGBench~\cite{OmniSVG}, which comprises MMSVG-Icon and MMSVG-Illustration. We report Success Rate, CLIP-T~\cite{CLIP}, Aesthetic Score~\cite{LAION-Aesthetic}, HPS v2~\cite{HPSv2}, and FID~\cite{FID}.

\noindent\textbf{Implementation details.}
The OmniSVG/Qwen2.5-VL-7B backbone remains entirely frozen, and only the proposed memory modules are optimized. We use 8 A100 80\,GB GPUs for training, with per-GPU batch size 4 and gradient accumulation 4, yielding an effective batch size of 128. We adopt AdamW~\cite{AdamW} with learning rate $5{\times}10^{-4}$, weight decay 0.01, 200 warm-up steps, gradient clipping at 1.0, and DeepSpeed ZeRO-2~\cite{DeepSpeed} for speed up. Retrieval is performed on an indexing system \cite{FAISS} built from the same 250K training/reference corpus, and reference features are precomputed offline. The number of references $K$ is 3, and the number of groups $G$ is 4. The numbers of slots in the panoramic and spotlight memories are $P=32$ and $S=12$, respectively. $d_q=1024$ in the Q-Former and $d_r=256$ in the router.

\noindent\textbf{Baselines.}
We compare against optimization-based vector generation methods, autoregressive text-to-SVG models, and frontier general-purpose LLM/VLM systems.

\noindent\textbf{Ablation protocol.}
All ablation experiments use a reduced-scale protocol with 10K training samples and a 1K held-out test set, and are used only for controlled relative comparison among architectural variants.

\subsection{Quantitative Results}
\label{sec:main_results}

Table~\ref{tab:main_results} reports the quantitative comparison on MMSVGBench. Compared with OmniSVG, which shares the same frozen backbone and training corpus, F$^3$SVG consistently improves or matches the key evaluation metrics on both MMSVG-Icon and MMSVG-Illustration, including Success Rate, CLIP-T, Aesthetic Score, and HPS. Since these gains are obtained without modifying the backbone or changing the autoregressive decoding paradigm, they indicate that the proposed retrieval-guidance memory modules improve prompt faithfulness and overall generation quality in a lightweight and architecture-preserving manner.

Compared with optimization-based methods, specialized autoregressive SVG generators, and frontier general-purpose models, F$^3$SVG provides a stronger overall balance under a shared evaluation protocol. Some large general-purpose models remain competitive on individual metrics, but F$^3$SVG is more consistently strong across the benchmark, suggesting that retrieval-grounded panoramic and spotlight memories provide an effective SVG-specific inductive bias for text-to-SVG generation.

\subsection{Qualitative Results}
\label{sec:qualitative_results}

Figure~\ref{fig:qualitative} presents representative qualitative comparisons across different generation paradigms. Optimization-based methods can produce visually rich outputs, but often yield cluttered or less coherent SVG structures due to iterative raster-space optimization. General-purpose models usually capture the coarse semantics of the prompt, yet tend to approximate objects using simplified geometric primitives, resulting in weaker local articulation. In contrast, F$^3$SVG better preserves part-specific geometry, contour structure, and spatial relationships, producing more complete and stylistically consistent vector graphics.

\begin{table}[t]
\centering
\caption{Ablation on memory architecture. `Pan.`: panoramic memory, `Spot.`: spotlight memory, `Rout.`: spotlight router.}
\label{tab:ablation}
\footnotesize
\setlength{\tabcolsep}{3pt}
\renewcommand{\arraystretch}{1.08}
\begin{tabular*}{\columnwidth}{@{\extracolsep{\fill}}lccccccc@{}}
\toprule
Variant & Pan. & Spot. & Rout. & FID$\downarrow$ & HPS$\uparrow$ & Aes.$\uparrow$ & CLIP-T$\uparrow$ \\
\midrule

\rowcolor{gray!8}
\multicolumn{8}{c}{\textbf{Architecture Variants}} \\

OmniSVG      & --          & --          & --          & 75.9 & 0.232 & 4.14 & 0.245 \\
\rowcolor{tabOurs}
Full         & \checkmark  & \checkmark  & \checkmark  & \textbf{66.8} & \textbf{0.254} & \textbf{4.76} & \textbf{0.296} \\
Pan. only    & \checkmark  & --          & --          & 68.6 & 0.245 & 4.47 & 0.274 \\
Pan.+Spot.   & \checkmark  & \checkmark  & --          & 68.3 & 0.253 & 4.50 & 0.273 \\
Spot. only   & --          & \checkmark  & --          & 73.7 & 0.234 & 4.16 & 0.248 \\
Spot.+Rout.  & --          & \checkmark  & \checkmark  & 71.0 & 0.245 & 4.21 & 0.251 \\

\midrule
\rowcolor{gray!8}
\multicolumn{8}{c}{\textbf{Input-Shuffle Sanity Checks}} \\

Shuf. Pan.   & \checkmark  & \checkmark  & \checkmark  & 75.2 & 0.233 & 4.15 & 0.246 \\
Shuf. Spot.  & \checkmark  & \checkmark  & \checkmark  & 72.9 & 0.234 & 4.17 & 0.247 \\
\bottomrule
\end{tabular*}
\end{table}

\begin{figure}[t]
  \centering
  \includegraphics[width=\columnwidth]{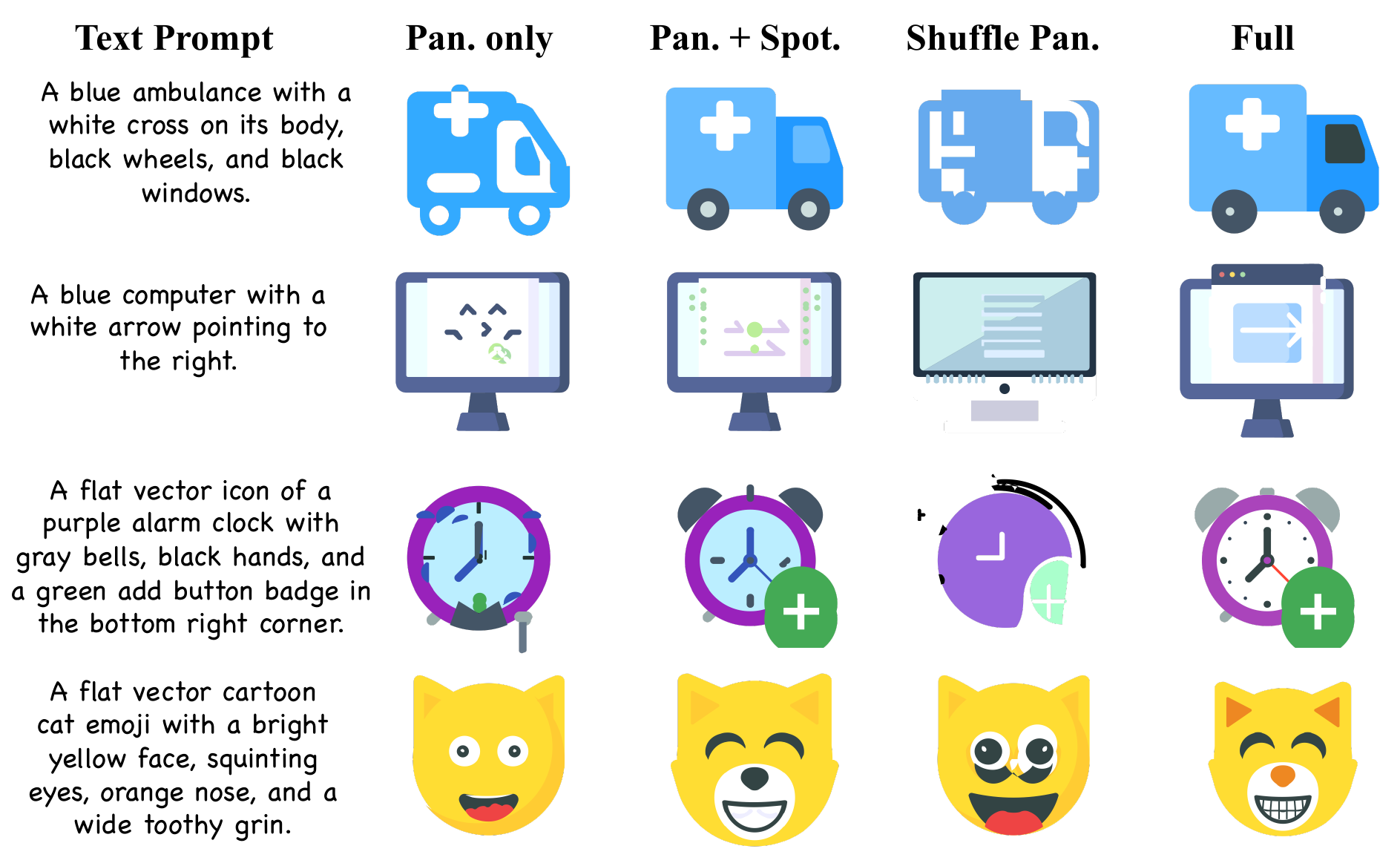}
  \caption{Qualitative ablation on memory architecture.
  \emph{Panoramic only} recovers coarse structure but often misses fine
  details; \emph{Panoramic + Spotlight} improves some local attributes
  but remains less stable without routing; \emph{Shuffle Pan.} disrupts
  global composition; and the \emph{Full} model produces the most
  complete and coherent SVGs, consistent with
  Table~\ref{tab:ablation}.}
  \Description{Qualitative comparison of memory architecture variants.
  The full model produces more complete and coherent SVGs than the
  panoramic-only, panoramic-plus-spotlight, and shuffled-panoramic
  variants.}
  \label{fig:ablation}
\end{figure}

\subsection{Ablation Study and Analysis}

\subsubsection{Ablation: Memory Architecture.}

Table~\ref{tab:ablation} compares variants of the proposed memory architecture, while Figure~\ref{fig:ablation} provides qualitative examples. The full model performs best across all metrics, demonstrating the benefit of combining panoramic memory, spotlight memory, and selective routing.

Among the variants, \emph{Panoramic only} performs second best and generally preserves coarse object structure, suggesting that panoramic memory provides the primary scaffold for global layout and composition. Adding spotlight memory further improves local details, but \emph{Panoramic + Spotlight} without routing remains weaker than the full model. This confirms that group-level context is most effective when selectively accessed rather than uniformly injected.

We further conduct two input-shuffle controls while keeping the architecture fixed. Both \emph{Shuf. Pan.} and \emph{Shuf. Spot.} degrade performance, with a larger drop for \emph{Shuf. Pan.}. The qualitative results show that mismatched panoramic inputs disrupt global composition. These controls confirm that the improvements arise from aligned retrieved references rather than additional parameters alone.

\subsubsection{Analysis: Structured Group-Level Reference.}

Our first design principle is to preserve the structural decomposition of retrieved references. We compare the full model with two flattened alternatives and one tag-removal variant. \emph{Dense Ref Attn} injects flattened scene and detail tokens through dual cross-attention, whereas \emph{Visual Prefix} prepends flattened reference tokens to the decoder input.

\begin{figure}[t]
  \centering
  \includegraphics[width=\columnwidth]{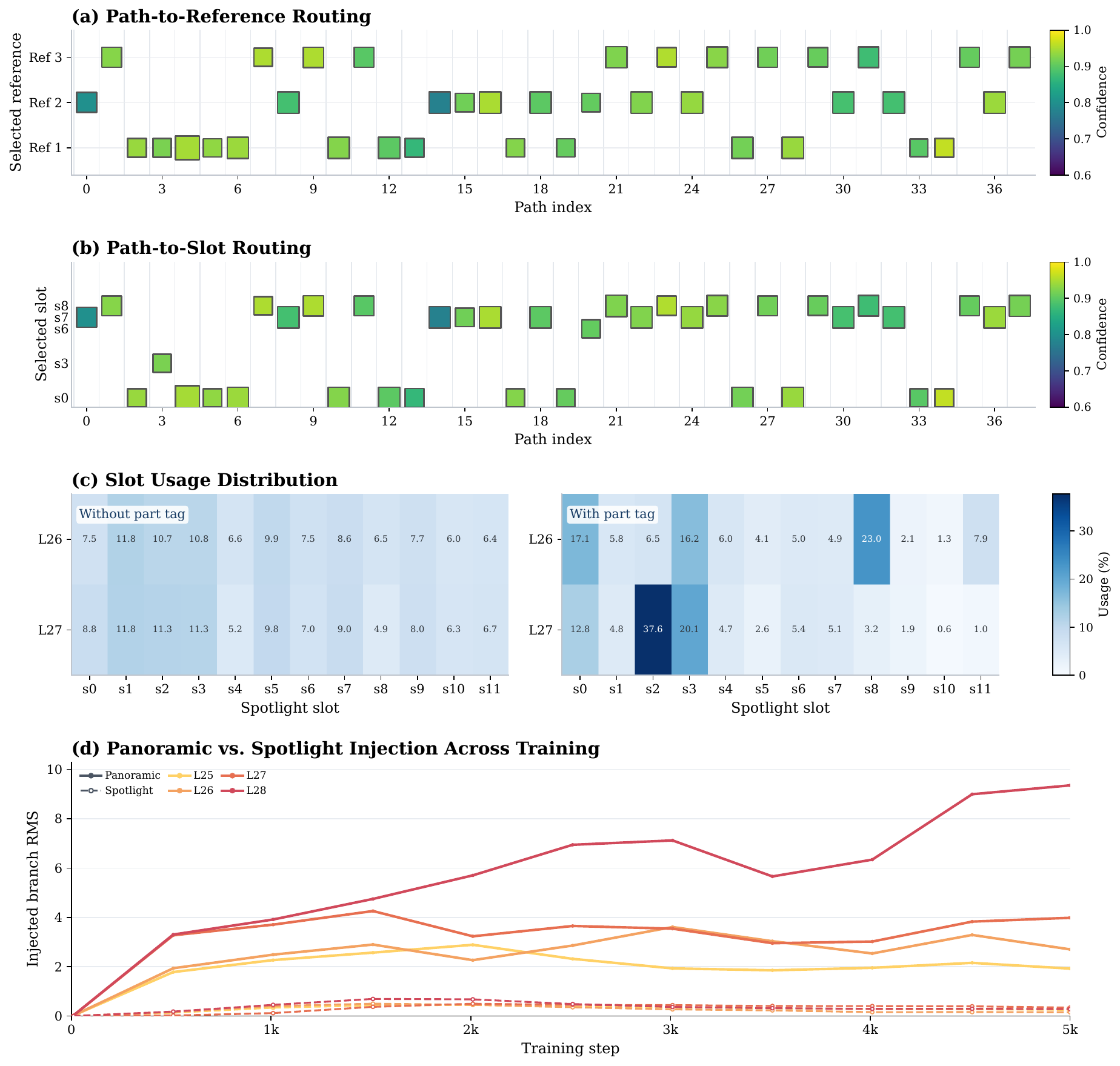}
 \caption{Routing diagnostics and training dynamics. (a,b) Path-level routing at decoder layer L26 for a test-holdout sample; color denotes mean routing confidence and square size denotes within-path routing consistency. (a) Dominant retrieved reference. (b) Dominant spotlight slot. (c) Slot-usage percentages in L26--L27 over 100 test-holdout samples, with and without part tags. (d) RMS magnitudes of panoramic and spotlight memory injections in L25--L28 during training.}
  \Description{mechanism_analysis}
  \label{fig:mechanism_analysis}
\end{figure}

The full model outperforms both alternatives, showing that retrieval benefits from hierarchical organization rather than merely additional visual tokens. The \emph{w/o spatial tags} variant further demonstrates the importance of positional and drawing-order cues. As shown in Figure~\ref{fig:mechanism_analysis}(c), removing these tags produces diffuse slot usage, whereas the full model develops clearer slot specialization.

\begin{table}[t]
\centering
\caption{Ablation on design principles. }
\label{tab:ablation_principles}
\footnotesize
\renewcommand{\arraystretch}{1.08}
\begin{tabular*}{\columnwidth}{@{\extracolsep{\fill}}l cccc@{}}
\toprule
Configuration & FID\,$\downarrow$ & CLIP-T\,$\uparrow$ & Aes.\,$\uparrow$ & HPS\,$\uparrow$ \\
\midrule
\textbf{Full (Ours)} & \textbf{66.8} & \textbf{0.2964} & \textbf{4.76} & \textbf{0.2538} \\
\midrule
\rowcolor{gray!8} \multicolumn{5}{c}{\textbf{Reference Organization}} \\[1pt]
\quad Dense Ref Attn    & 79.4 & 0.2433 & 4.37 & 0.2396 \\
\quad Visual Prefix     & 81.6 & 0.2514 & 4.21 & 0.2350 \\
\quad w/o spatial tags  & 73.3 & 0.2716 & 4.46 & 0.2435 \\
\addlinespace[3pt]
\rowcolor{gray!8} \multicolumn{5}{c}{\textbf{Memory Access}} \\[1pt]
\quad Top-12 (all slots)& 71.7 & 0.2735 & 4.47 & 0.2447 \\
\quad w/o confidence    & 71.3 & 0.2717 & 4.47 & 0.2439 \\
\quad Random slot       & 82.5 & 0.2492 & 4.18 & 0.2346 \\
\addlinespace[3pt]
\rowcolor{gray!8} \multicolumn{5}{c}{\textbf{Injection Depth \& Gating}} \\[1pt]
\quad Uniform 4 layers  & 72.0 & 0.2706 & 4.45 & 0.2431 \\
\quad Last layer only   & 72.5 & 0.2719 & 4.48 & 0.2436 \\
\quad Fixed scale 0.03  & 72.7 & 0.2722 & 4.74 & 0.2440 \\
\bottomrule
\end{tabular*}
\end{table}

\subsubsection{Analysis: Selective Reference Routing.}

The second design principle is that local group reference should be accessed selectively rather than broadcast uniformly. We test this with three routing ablations. \emph{Top-12} replaces sparse top-1 access with dense aggregation over all spotlight slots. \emph{w/o confidence} retains top-1 routing but removes entropy-based confidence modulation. \emph{Random slot} keeps the same architecture but replaces the selected top-1 slot with a random alternative, decoupling slot choice from the current decoding state while preserving the same memory capacity.

The full model outperforms all three variants (Table~\ref{tab:ablation_principles}), confirming that the benefit of spotlight memory depends on how local reference is accessed rather than on the mere presence of extra memory tokens. Figure~\ref{fig:mechanism_analysis}(a,b) provides a path-level view of this behavior on a test-holdout sample at decoder layer L26. Each square corresponds to one SVG path; color denotes mean token-level routing confidence, and square size denotes within-path routing consistency, i.e., the fraction of tokens whose top-1 routing decision agrees with the path-level dominant slot. Panel (a) shows the dominant retrieved reference, and panel (b) shows the dominant spotlight slot. Most squares are large and brightly colored, indicating that these per-path routing decisions are both internally consistent and made with high confidence.

 The ablations in Table~\ref{tab:ablation_principles} support the same conclusion. Exposing all spotlight slots to every decoding step weakens performance, showing that dense broadcast is less effective than sparse access. Removing confidence modulation also degrades performance, indicating that the model benefits not only from deciding which local reference to access, but also how strongly to trust it. The \emph{Random slot} variant further supports this interpretation: replacing the routed slot with a random one weakens performance, confirming that even a lightweight local branch is most useful when the accessed slot remains aligned with the current decoding state.

\subsubsection{Analysis: Late-Layer Memory Injection.}

The third design principle is that external visual reference is most effective when concentrated in the late decoder layers. In the full model, memory is injected into layers 25--28. We compare against \emph{Uniform 4 layers} (layers 7, 14, 21, 28), \emph{Last layer only}, and \emph{Fixed scale 0.03}, which replaces learnable signed gates with a fixed injection scale (Table~\ref{tab:ablation_principles}).

The full model outperforms both depth variants. \emph{Uniform 4 layers} is weaker despite having the same parameter count, indicating that early layers do not benefit from direct visual grounding. \emph{Last layer only} is also suboptimal, showing that a single intervention is too narrow to fully shape the SVG program. Memory should thus enter neither too early nor too narrowly, but across a contiguous late-layer band.

\emph{Fixed scale 0.03} removes the model's ability to learn separate injection strengths for the two branches. Figure~\ref{fig:mechanism_analysis}(d) reveals why this matters: over training, the learned gates assign substantially larger magnitudes to the panoramic branch than to the spotlight branch, with panoramic RMS dominating in L27--L28 while spotlight injection stays near zero. The model thus discovers a hierarchical strategy on its own: panoramic memory provides the global visual scaffold, while the spotlight memory provides lightweight local refinement.

\section{Conclusion}

We introduced \emph{Fetch, Frame, and Focus} (F$^{3}$SVG), a retrieval-augmented framework for decoder-side visual guidance in autoregressive text-to-SVG generation. Our method retrieves relevant reference SVGs, preserves them as scene-level and group-level visual references, and injects the resulting panoramic spotlight memory into the late decoder layers of a frozen autoregressive decoder. This design consistently improves generation quality on MMSVGBench while preserving single-pass decoding and the backbone architecture. Our analysis further shows that effective reference-guided SVG generation depends on preserving structural decomposition, selectively accessing group-level context, and integrating visual guidance in late decoder layers. We hope these findings can support future work on stronger autoregressive SVG generation through lightweight and structured visual reference integration.

\begin{acks}
This work was supported by the Shenzhen Science and Technology Program
(Grant No. QNXMA20250701093544048) and National Natural Science Foundation of China (NSFC) under Grant No.62372482. Hanhui Li is the corresponding author.
\end{acks}

\bibliographystyle{ACM-Reference-Format}
\balance
\bibliography{sample-base}

\end{document}